\documentclass[conference]{IEEEtran}
\IEEEoverridecommandlockouts

\makeatletter
\def\ps@IEEEtitlepagestyle{%
  \def\@oddfoot{\mycopyrightnotice}%
  \def\@evenfoot{}%
}
\def\mycopyrightnotice{%
  {\footnotesize 979-8-3195-2824-7/27/\$31.00~\copyright~2027 IEEE\hfill}%
  \gdef\mycopyrightnotice{}
}
\makeatother

\usepackage[T1]{fontenc}
\usepackage{cite}
\usepackage{amsmath,amssymb,amsfonts}
\usepackage{graphicx}
\usepackage{textcomp}
\usepackage{xcolor}
\usepackage{booktabs}
\usepackage{array}
\usepackage{multirow}
\usepackage{url}
\usepackage{tikz}
\usetikzlibrary{arrows.meta,decorations.pathreplacing}

\graphicspath{{pictures/}}

\usepackage{eso-pic}
\newcommand\AtPageUpperMyright[1]{\AtPageUpperLeft{%
 \put(\LenToUnit{0.17\paperwidth},\LenToUnit{-0.8cm}){%
     \parbox{0.9\textwidth}{\raggedleft\fontsize{8}{11}\selectfont #1}}%
 }}%
\newcommand{\conf}[1]{%
\AddToShipoutPictureBG*{%
\AtPageUpperMyright{#1}
}
}

\begin{document}

\title{Filling Long Gaps in Wind and Irradiance Records with a Global
Temporal Fusion Transformer
\thanks{This work was supported by the German Federal Ministry of Research,
Technology and Space under Grant 13FH587KX1 (FederatedForecasts).}
}

\author{\IEEEauthorblockN{Viktor Walter}
\IEEEauthorblockA{\textit{Faculty of Management Science and Engineering} \\
\textit{Karlsruhe University of Applied Sciences}\\
Karlsruhe, Germany \\
viktor.walter@h-ka.de}
\and
\IEEEauthorblockN{Andreas Wagner}
\IEEEauthorblockA{\textit{Fraunhofer Institute for Industrial Mathematics}\\
\textit{and Karlsruhe University of Applied Sciences}\\
Kaiserslautern and Karlsruhe, Germany \\
andreas.wagner@h-ka.de}
}

\maketitle
\conf{\textit{Proc. of International Conference on Artificial Intelligence, Computer, Data Sciences and Applications (ACDSA 2027) \\
2-4 February 2027, Rio de Janeiro-Brazil}}

\begin{abstract}
Wind and photovoltaic generation rest on measured wind speed and irradiance.
In one German station
network, 94 irradiance and 204 wind stations carry 3260 interior gaps over
three years, and gaps beyond 48 hours hold 76 and 80\,\% of the
missing time. Temporal interpolation, the state of practice, fails on long
gaps, where it must give way to a meteorological source that covers the gap: the ERA5 reanalysis for wind speed,
and for irradiance the CAMS satellite retrieval, closer to the measurement
than ERA5. We
formulate gap filling as masked imputation with that source as covariate and
train one temporal fusion transformer per resource for a national
network, with the station identity as a learned embedding, where earlier work
fits one model per site. On held-out test data the wind model reaches a skill of
0.60 against the reanalysis in a one-hour gap and 0.46 with the window fully
masked. Against the
satellite the irradiance skill is 0.29 and 0.24 for the global and 0.45 and
0.36 for the diffuse component. The model holds the wind distribution where pointwise regressions
deflate it. At a site never seen in training the irradiance model keeps a
skill of 0.18 where it has 0.23 at a known station, while the wind model
falls from 0.47 to 0.06.
\end{abstract}

\begin{IEEEkeywords}
missing data imputation, solar irradiance, wind speed, temporal fusion
transformer, reanalysis, satellite retrieval
\end{IEEEkeywords}

\section{Introduction}
\label{sec:intro}

Wind and photovoltaic resource assessment rests on measured wind speed and irradiance
\cite{carta2013mcp, polo2016siteadaptation}. The German Meteorological
Service (Deutscher Wetterdienst, DWD) operates one station network that
serves both, recording global and diffuse horizontal irradiance (GHI, DHI)
and wind speed at ten-minute resolution and publishing them openly
\cite{dwd2026cdc}.

Its irradiance and wind records have gaps of similar shape.
Over three years the 94 irradiance stations contain 1398
interior gaps covering 49\,858 hours and the 204 wind stations 1862 gaps
covering 71\,090 hours. The median gap is three and five hours, yet the gaps
beyond 48 hours hold 76.0 and 80.1\,\% of the missing hours. The state of
practice, temporal interpolation \cite{denhard2022gapfill}, draws on nothing
but the target series, which is enough across an hour but not across a day,
so a long gap needs a source that covers it.

The fifth-generation reanalysis of the European Centre for Medium-Range
Weather Forecasts (ERA5) \cite{hersbach2020era5} is the established fallback
where measurements are unavailable \cite{houndekindo2025era5bc}. At our
stations and over the full record it carries a median root mean square error (RMSE) of 1.18\,m/s
against the measured wind speed, an $R^2$ of 0.58. For irradiance the radiation
service of the Copernicus Atmosphere Monitoring Service (CAMS) derives surface irradiance from geostationary
imagery \cite{schroedter2017cams} and cuts the ERA5 error from 102.9 to
64.8\,W/m$^2$ for GHI and from 62.0 to 46.7\,W/m$^2$ for DHI. For wind speed
over land no such product exists. We call ERA5 for wind and CAMS for
irradiance the gap-free source.

At a grid spacing of about 31\,km the irradiance error of the reanalysis is
dominated by unresolved cloud, a transient field that the satellite retrieval
largely resolves. The wind speed error is dominated by unresolved terrain, a
static field: 28 of the 204 stations have a negative $R^2$ against ERA5,
almost all of them summits and exposed sites. One error source changes by the hour, the
other is a fixed property of the site and is therefore learnable. Our
contributions are:

\begin{itemize}
\item \textbf{One global model per resource.} Earlier work fits one model per
      site \cite{dong2026residual}, or per site and variable. We train a single imputation model for a
      national network, all 204 wind and all 94 irradiance stations, with the station identity as a learned embedding. The model is
      a temporal fusion transformer (TFT) \cite{lim2021tft} turned into a masked
      imputer, with bidirectional encoding as in
      \cite{medina2025tftimputation} and attention without a causal mask.
\item \textbf{How far the station's own measurement can be dispensed with.} We
      measure how filling quality depends on gap length, down to fully masked
      windows, the regime that holds at least 76\,\% of the
      missing hours. Skill is reported against the best uncorrected source of
      each resource, and the distribution is scored separately.
\item \textbf{What transfers to a new site depends on the resource.} We hold
      whole stations out and report what a global model is worth where it has
      no learned identity. That is a constraint on use, and no
      single-resource study can establish it.
\end{itemize}

\section{Related Work}
\label{sec:related_work}

\textbf{Gap filling} of solar records works without exogenous information:
Denhard et al. \cite{denhard2022gapfill} compare eight methods on the clearness index at seven SURFRAD and NREL sites. Linear
and Stine interpolation win, the bias grows with gap length, and their last
bounded gap class ends at 2.5 hours, which is where our problem begins. For
wind, Dong et al. \cite{dong2026residual} combine ERA5 fields, target history
and neighboring stations in a residual framework at the FINO1 and FINO3
offshore platforms on gaps of 6, 24 and 72 hours. Their construction is the ancestor of ours: we carry it from two masts to a
network, from set block lengths to the observed gap distribution, and to
irradiance, and Section~\ref{subsec:res_gaplength} measures what the
transformer adds beyond it.

\textbf{Per-station correction.} Correcting a satellite or reanalysis product
against a short ground record is its own literature, in practice by a linear
regression or a quantile mapping per station \cite{polo2016siteadaptation},
and Houndekindo and Ouarda \cite{houndekindo2025era5bc} correct ERA5 wind
speeds with recurrent and transformer models, our architectural template. All such work corrects a complete series, with no mask,
no gap length and no context around a gap. The site-adaptation and the
wind-resource literature prescribe the same construction: a regression fitted
per station between the measurement and a long gap-free reference over
the period in which both exist \cite{carta2013mcp, polo2016siteadaptation}.
It is also how a gap is filled, and so the natural competitor here.
Its weakness comes from the training objective, not the model class: a
squared error drives any estimator toward an average, whose variance falls
short of the target's by exactly the residual variance
\cite{vonstorch1999inflation}, the more so the less the predictors explain.
Our own loss is of the same family, so Section~\ref{subsec:res_distribution}
reports what is left of the effect. Rad et al. \cite{rad2026era5recon} reconstruct nine
variables at 464 stations from ERA5, pointwise and with one model per station
and variable.

\textbf{Deep imputation} treats the problem as reconstruction and has
converged on bidirectional recurrence \cite{cao2018brits}, graph propagation
over a sensor network \cite{cini2022grin} and masked self-attention
\cite{du2023saits}. We adopt their evaluation protocol, gaps cut into
complete series and scored only on the hidden values. None of them has a gap-free estimate of the
missing quantity, so a long gap can only be bridged from other sensors. We put
a model of the atmosphere into the window instead. A TFT with a bidirectional encoder has
already imputed the movement tracks of marine animals
\cite{medina2025tftimputation}. Removing the causal mask is our addition, and
Section~\ref{subsec:model} reports what it is worth.

\section{Method}
\label{sec:methodology}

\subsection{Task formulation}
\label{subsec:task}

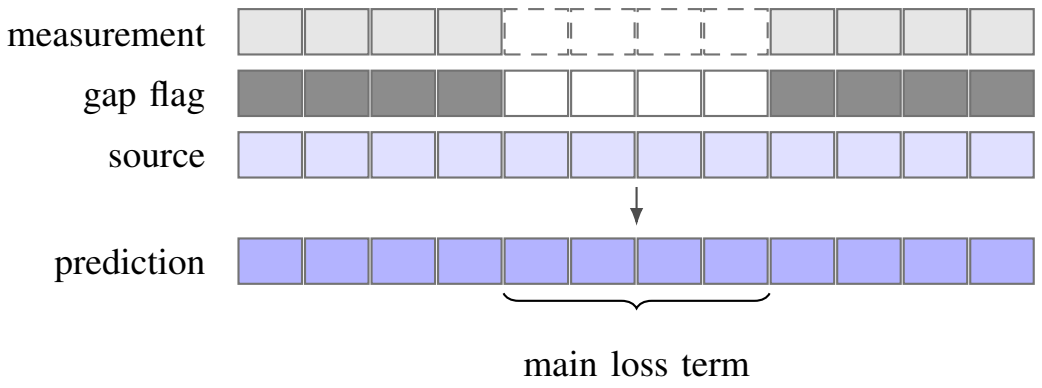
\begin{figure}[t]
  \centering
\begingroup
\begin{tikzpicture}[x=4.4mm, y=3.7mm, font=\scriptsize,
  zelle/.style={draw=black!55, minimum width=4.2mm, minimum height=3.0mm,
                inner sep=0pt, anchor=south west},
  sicht/.style={zelle, fill=black!10},
  luecke/.style={zelle, fill=white, draw=black!55, densely dashed},
  quelle/.style={zelle, fill=blue!12},
  vorh/.style={zelle, fill=blue!30}]

\foreach \i in {0,...,11} {
  \ifnum\i<4 \node[sicht] at (\i,4.8) {}; \else
  \ifnum\i>7 \node[sicht] at (\i,4.8) {}; \else
  \node[luecke] at (\i,4.8) {}; \fi\fi}
\node[anchor=east] at (-0.2,5.15) {measurement};

\foreach \i in {0,...,11} {
  \ifnum\i<4 \node[zelle, fill=black!45] at (\i,3.7) {}; \else
  \ifnum\i>7 \node[zelle, fill=black!45] at (\i,3.7) {}; \else
  \node[zelle, fill=white] at (\i,3.7) {}; \fi\fi}
\node[anchor=east] at (-0.2,4.05) {gap flag};

\foreach \i in {0,...,11} {\node[quelle] at (\i,2.6) {};}
\node[anchor=east] at (-0.2,2.95) {source};

\draw[-{Latex[length=1.2mm]}, black!70] (6,2.45) -- (6,1.75);

\foreach \i in {0,...,11} {\node[vorh] at (\i,0.7) {};}
\node[anchor=east] at (-0.2,1.05) {prediction};

\draw[decorate, decoration={brace, amplitude=1.0mm, mirror}]
     (4,0.55) -- (8,0.55);
\node[anchor=north] at (6,-0.15) {main loss term};

\end{tikzpicture}
\endgroup
  \caption{What the TFT sees at a gap. Without the gap flag a zeroed gap and a genuine zero, a night step or a calm hour, would be
  the same input. The gap-free source covers the whole window.}\label{fskizze}
\end{figure}

Let $y_{s,t} \in \mathbb{R}^{K}$ denote the measurement at station $s$ and
time step $t$, with $K = 2$ for irradiance, where the channels are GHI and
DHI, and $K = 3$ for wind, where they are the speed and the sine and cosine of
the direction. A training example is a window of $T = 48$ consecutive steps of one
station, each an hour for wind and half an hour for irradiance, so 48 and 24
hours. On the validation folds, windows of 24 to 96 hours moved the skill by at
most 0.013, without a trend. Inside the window a
single contiguous artificial gap of length $L$ is placed, the station's own
measurement channel is set to zero there, and a second channel marks where this was done
(Fig.~\ref{fskizze}). The model predicts at
every position of the window.

Two properties separate this task from forecasting. Measurements after the gap
are legitimately available, because a gap is filled after the fact and not in
real time, and the gap-free source is never masked. The first removes any reason
for causal masking. The second makes the gap-free source carry the
information wherever the station's own measurement is absent.

\subsection{Target parameterization}
\label{subsec:target}

The resources differ in the form of the measurement the network regresses.

\emph{Irradiance.} GHI and DHI are regressed in W/m$^2$, standardized with the
mean and standard deviation of the training stations. The clear-sky index
$k_c = \mathrm{GHI}/\mathrm{GHI}_{\mathrm{clear}}$ and the direct fraction
enter as inputs (Table~\ref{tab:kovariaten}). Every station shares the
diurnal cycle, so raw GHI correlates at about 0.99 between any two points in
Germany, through shared solar geometry rather than a shared cloud field. Only
the modulation by cloud, which the clear-sky index isolates, varies from place
to place.

\emph{Wind speed.} Three forms are
established, none preferred in advance: the absolute speed, the
residual against ERA5 \cite{dong2026residual}, and the time-resolved scaling
factor $v_{\mathrm{obs},t}/v_{\mathrm{ERA5},t}$
\cite{houndekindo2025era5bc}. The choice is left to the hyperparameter search,
which selected the scaling factor. The network's output multiplies the ERA5
speed, so the loss is computed in m/s and a near-zero speed never enters a
denominator. Every prediction is transformed back to physical units before scoring.

Wind direction is regressed as the pair $(\sin\varphi, \cos\varphi)$ rather
than as an angle, to avoid the jump at 360$^\circ$. The angle is recovered with the two-argument
arctangent, and one network predicts speed and direction as three output
channels.

\subsection{Model}
\label{subsec:model}

The model is a TFT \cite{lim2021tft} converted from forecasting to
imputation. Three things differ from the
forecasting formulation.

\emph{One input stream instead of two.} The forecasting architecture separates
covariates known only for the past from those known for past and future. That
distinction is empty here, because the source is available at every position
and the measurement at every position outside the gap. All covariates
therefore pass through one variable selection network, the TFT's input gate,
instead of two.

\emph{A bidirectional encoder and unmasked attention.} The recurrent encoder
runs in both directions, following \cite{medina2025tftimputation}, and the
attention has no causal mask, which is our addition, so every position sees
the whole window. On the validation folds, restoring the mask costs 0.096 in
skill at a one-hour gap for wind and 0.083 for GHI, falling to 0.016 and 0.019
at 24 hours.

\emph{An output at every position.} The prediction head is applied to all $T$
positions rather than to a forecast horizon, and which positions count is
decided by the mask outside the model.

The recurrent encoder supplies the order information, so no positional
encoding is used and the parameter count does not depend on the window length.
Station identity enters as a learned embedding. Whether terrain descriptors
are carried alongside it is decided per resource by the hyperparameter search
(Section~\ref{subsec:hpo}), not assumed.

\subsection{Covariates}
\label{subsec:features}

Table~\ref{tab:kovariaten} lists what every position of the window carries.

\begin{table}[t]
\caption{Inputs at every window position. A masked or missing value is set to
zero and flagged by its own channel.}
\label{tab:kovariaten}
\begin{center}
\scriptsize
\setlength{\tabcolsep}{3pt}
\begin{tabular}{@{}l>{\raggedright\arraybackslash}p{3.62cm}>{\raggedright\arraybackslash}p{3.62cm}@{}}
\toprule
& Irradiance & Wind \\
\midrule
Records & GHI, DHI, gap flag & speed, gap flag, direction (sine, cosine) \\
Time & \multicolumn{2}{l@{}}{hour of day as sine and cosine} \\
Neighbors & 4 nearest: measurement, gap flag & 5 nearest: measurement, gap
 flag, direction, ERA5 speed at own grid point \\
Satellite & CAMS: 10 channels at the station, GHI and DHI at 8 ring points
 & no product exists \\
Reanalysis & ERA5: 8 fields at 4 nearest grid points & ERA5: 13 fields at the
 nearest grid point \\
Derived & clear-sky index, direct fraction, from both sources & shear between
 10 and 100\,m speed \\
Static & station embedding (dim.\ 23) & station embedding (dim.\ 29),
 elevation, slope, aspect, roughness, elevation spread, dissection,
 topographic position at two radii \\
\bottomrule
\end{tabular}
\end{center}
\end{table}

Three of these are choices rather than inventory. The satellite ring adds global and
diffuse irradiance around the station's own CAMS values, closer than any
neighboring station: four points north, east, south and west on each of two
rings, at 3 and 8\,km. On the
validation folds the ring raises the GHI skill at a six-hour gap from 0.123
to 0.186. The ERA5 wind enters as a speed and a direction rather than
as its two components, so the direction sector is available as the per-station
regressions use it \cite{carta2013mcp} and the speed is not fed in twice. And for wind ERA5 is read at the nearest grid point only,
since the four corners of the enclosing cell moved the validation loss by
0.26\,\%, a tenth of the spread between folds.
Spatial breadth is carried by the neighboring stations, each with its own grid
point.

\subsection{Training objective}
\label{subsec:loss}

The first two terms of each loss are the joint optimization of SAITS
\cite{du2023saits}, which trains an imputer on artificially masked positions
and on the observed ones at the same time. Irradiance adds a third term for a
physical constraint, wind a second target instead:

\begin{align}
\mathcal{L}_{\mathrm{irr}} &= \mathcal{H}^{\mathrm{ghi,dhi}}_{\mathcal{M}}
   + w_{\mathrm{rec}} \mathcal{H}^{\mathrm{ghi,dhi}}_{\mathcal{V}}
   + w_{\mathrm{con}} \mathcal{C}_{\mathcal{M}}
   \label{eq:loss_irr} \\[6pt]
\mathcal{L}_{\mathrm{wind}} &= \mathcal{H}^{\mathrm{ws}}_{\mathcal{M}}
   + w_{\mathrm{rec}} \mathcal{H}^{\mathrm{ws}}_{\mathcal{V}}
   + w_{\mathrm{dir}} \bigl( \mathcal{H}^{\mathrm{dir}}_{\mathcal{M}}
   + w_{\mathrm{rec}} \mathcal{H}^{\mathrm{dir}}_{\mathcal{V}} \bigr)
   \label{eq:loss_wind}
\end{align}

$\mathcal{H}$ is the Huber loss, squared below a threshold $\delta$ and
linear above it, so that a few large errors do not dominate the gradient. Its
superscript names the channels it averages over, jointly, so that a step with
only one of them valid does not count twice, $\mathrm{dir}$ being the pair
$(\sin\varphi, \cos\varphi)$. The subscript names the positions: the masked
targets $\mathcal{M}$, which are the task, or the visible ones $\mathcal{V}$,
where mapping the source to the measurement although the answer is visible
stabilizes the representation without touching the reported metric. The third
irradiance term $\mathcal{C}$ is the mean of $\max(0, \hat{y}^{\mathrm{dhi}}
- \hat{y}^{\mathrm{ghi}})$ and so penalizes, one-sidedly, a diffuse component
above the global one, which is physically impossible.
$w_{\mathrm{rec}}$ and $w_{\mathrm{con}}$ are searched, not set, and came out
at 0.12 for wind and 0.086 and 0.095 for irradiance, while $w_{\mathrm{dir}}$
is held at one. The threshold $\delta$ is internal to $\mathcal{H}$ and set per
channel group rather than searched, since it scales the pruning signal:
1.0\,m/s for the speed, 50\,W/m$^2$ for irradiance, and 0.3 for the direction
pair.

\subsection{Gaps longer than the window}
\label{subsec:tiling}

A gap of 200 hours does not fit into a 48-hour window. In application a
window is laid over the gap every 12 hours, plus one centered on it, and each
missing step is averaged over the windows that cover it. The inner windows
are fully masked, which is
not the same as no information: the gap-free source, the static inputs and
the neighboring stations remain. A fully masked window, the case the
application depends on, is therefore a regular training case and its own gap
length in the evaluation.

\section{Experimental Setup}
\label{sec:experimental}

\subsection{Data}
\label{subsec:data}

Both resources come from the same DWD network over 2023-07-24 to
2026-07-31, irradiance from 94 of the 204 wind stations. Wind runs on the hourly ERA5 grid, irradiance on 30 minutes, the
least common multiple of the ten-minute measurement and the 15-minute CAMS
product, so that neither observational source is interpolated.

CAMS \cite{schroedter2017cams} is requested at the station coordinates and at
the eight ring points, each at its own terrain elevation from the Copernicus
GLO-30 elevation model, because the clear-sky part of the retrieval depends on
it. ERA5 \cite{hersbach2020era5} carries no diffuse field, so the diffuse
reference is formed from its global and beam horizontal irradiance (BHI) as
$\mathrm{DHI} = \max(\mathrm{GHI} - \mathrm{BHI}, 0)$. Irradiance is scored by day only, where the
McClear clear-sky GHI of CAMS exceeds 10\,W/m$^2$. Quality control applies the
extremely rare limits of Long and Shi \cite{longshi2008qc} and
$\mathrm{DHI} \le \mathrm{GHI}$ to irradiance, and to wind speed a range of
0 to 60\,m/s with at least one ten-minute value per hour.

\subsection{Cross-validation and artificial gaps}
\label{subsec:cv}

Three folds are drawn over (station, day) cells, because hourly folds would be the
random cross-validation that Roberts et al. \cite{roberts2017cv} show
to underestimate predictive error. The folds do not hold out whole stations,
because gaps are filled at stations the model knows, and in hindsight, where
concurrent measurements at other stations are legitimately available and the
best predictor of a gap. A station left out of
training would have no trained embedding, and cross-validation would measure
the unseen-station case, which Section~\ref{subsec:res_lso} treats
separately. Imputation on traffic and energy data makes the same choice
\cite{cini2022grin}. First, 15\,\% of
the cells are set aside as a test set under a separate seed, before any
tuning. Cross-validation carries the hyperparameter
search and the number of epochs, and every number in
Section~\ref{sec:results} comes from one model per resource evaluated once on
those cells.

In training, gap lengths are drawn from the empirical distribution over the
real gaps of the network, weighted by the number of gaps rather than by their
hours, and the gap is placed at random, which exposes the model to one-sided
and two-sided context. During evaluation it is centered, the operational
situation. Placing it at the edge instead costs 0.068 in wind skill at a one-hour gap and 0.024 and 0.043 for
GHI and DHI, and nothing at all in a fully masked window. Its length is fixed
per group, $L \in \{1, 3, 6, 12, 24\}$ hours for wind and $\{1, 3, 6, 12\}$
for irradiance, whose 24-hour window leaves no context around a longer gap,
plus the fully masked window in both cases.

\subsection{Metrics and baselines}
\label{subsec:metrics}

All metrics are computed per station and aggregated as the median over
stations. The headline quantity is the skill against the best uncorrected
source per resource, CAMS for irradiance and ERA5 for wind speed,

\begin{equation}
\mathrm{Skill} = 1 - \frac{\mathrm{RMSE}_{\mathrm{model}}}{\mathrm{RMSE}_{\mathrm{ref}}}.
\label{eq:skill}
\end{equation}

Section~\ref{sec:intro} quotes source errors over the full record,
Table~\ref{tab:split} on the evaluated positions. For wind, metrics are
additionally broken down into lowland, hill and summit bands split at 300 and
700\,m and into four wind
classes cut at 5, 10 and 15\,m/s. Which class an hour falls into is decided
by the ERA5 wind speed, and the sky condition by the satellite's clear-sky
index, cut at 0.35 and 0.75 into overcast, broken and clear skies, never by
the measurement, which would select the hours in which it happened to be
large. The distribution is scored with the Perkins skill score
\cite{perkins2007pss}, the overlap of the predicted and the observed
distribution.

The competitors run under the identical protocol, on the same windows and the
same evaluated positions: the uncorrected source itself, linear
interpolation and persistence, both on the clearness index for irradiance and
on the measurement for wind, and the pointwise learned methods both
literatures prescribe. The irradiance interpolation normalizes on the
top-of-atmosphere irradiance rather than on the clear-sky envelope, as its own
literature does \cite{denhard2022gapfill}. The strongest pointwise competitor
is one global gradient boosting model per resource, given everything of
Table~\ref{tab:kovariaten} the TFT sees at the step it fills. The per-station ones
are quantile mapping and a linear regression on the full source set. Because
the learned pointwise ones read only quantities from the step they fill,
their skill is by construction independent of the gap length. Interpolation and persistence read the edges of the gap
and degrade with it.

The strongest competitor extends the residual construction of Dong et al.
\cite{dong2026residual} from one model per mast to one global bidirectional
gated recurrent unit network (Bi-GRU) per resource, with the TFT's inputs,
station embedding and protocol. It lacks the TFT's variable selection, gated
residual networks, static encoders and attention, and for wind it learns the
residual rather than the scaling factor.

\subsection{Training}
\label{subsec:hpo}

Hyperparameters are searched per resource with Optuna, using a tree-structured
Parzen estimator and successive halving, maximizing the mean skill over the
gap lengths. The search selected a hidden width of 124 for
wind and 64 for irradiance, with four attention heads, one recurrent layer and
a dropout of 0.1 for both. It could also drop the terrain descriptors or the
station embedding. It kept both for wind, where the embedding alone never
reached the twenty best trials, and dropped the
terrain for irradiance. Terrain is therefore worth something for wind and nothing for
irradiance. The number of epochs comes from early stopping on the validation loss of each
fold, 81 for wind and 3 for irradiance, where a wind epoch draws 400\,000
windows and an irradiance epoch runs over all 4.5 million, and the final model is then trained
for that many epochs on everything outside the test cells. Training took 13.0
and 3.5 hours on a single NVIDIA RTX A6000. The TFT has 4.8 and 2.4 million
parameters, the Bi-GRU 0.20 and 0.06 million.

\section{Results}
\label{sec:results}

Table~\ref{tab:split} states the TFT in absolute terms. On the test cells the TFT is not
worse than in cross-validation for wind speed, GHI and DHI.

\begin{table}[t]
\caption{The TFT against the uncorrected source it has to beat, median over
stations. Direction is scored as circular RMSE.}
\label{tab:split}
\begin{center}
\footnotesize
\setlength{\tabcolsep}{3pt}
\begin{tabular}{@{}llrrrrrr@{}}
\toprule
& & \multicolumn{3}{c}{one-hour gap} & \multicolumn{3}{c}{fully masked} \\
\cmidrule(lr){3-5}\cmidrule(l){6-8}
& & RMSE & $R^2$ & skill & RMSE & $R^2$ & skill \\
\midrule
\multicolumn{2}{@{}l}{\emph{Wind speed, m/s}} \\
& ERA5, uncorrected & 1.186 & 0.585 & --- & 1.186 & 0.585 & --- \\
& cross-validation & 0.472 & 0.938 & 0.601 & 0.661 & 0.872 & 0.452 \\
& test & 0.464 & 0.936 & 0.603 & 0.646 & 0.878 & 0.458 \\
\addlinespace
\multicolumn{2}{@{}l}{\emph{Wind direction, deg}} \\
& ERA5, uncorrected & 38.0 & --- & --- & 38.0 & --- & --- \\
& cross-validation & 21.1 & --- & 0.420 & 28.2 & --- & 0.241 \\
& test & 21.4 & --- & 0.427 & 27.9 & --- & 0.254 \\
\addlinespace
\multicolumn{2}{@{}l}{\emph{GHI, W/m$^2$}} \\
& CAMS, uncorrected & 64.3 & 0.924 & --- & 64.3 & 0.924 & --- \\
& cross-validation & 46.9 & 0.960 & 0.273 & 49.3 & 0.956 & 0.227 \\
& test & 46.0 & 0.962 & 0.286 & 48.8 & 0.957 & 0.240 \\
\addlinespace
\multicolumn{2}{@{}l}{\emph{DHI, W/m$^2$}} \\
& CAMS, uncorrected & 46.2 & 0.781 & --- & 46.2 & 0.781 & --- \\
& cross-validation & 25.8 & 0.929 & 0.440 & 29.8 & 0.906 & 0.346 \\
& test & 25.4 & 0.932 & 0.448 & 29.3 & 0.910 & 0.358 \\
\bottomrule
\end{tabular}

\end{center}
\end{table}

\begin{figure*}[t]
  \centering
  \includegraphics[width=\textwidth]{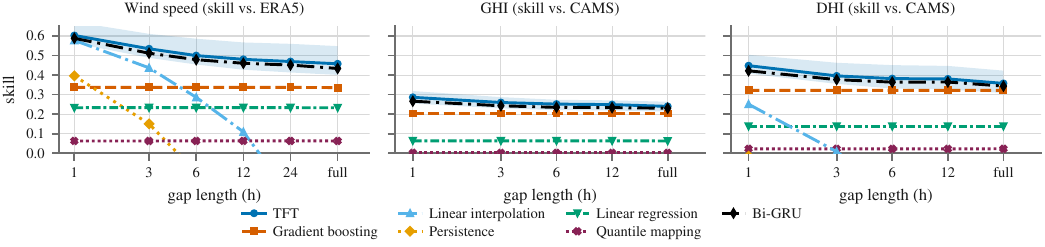}
  \caption{Skill against gap length, median over stations, band is the TFT's
  interquartile range. Each panel is scored against its own resource's best
  uncorrected source, so levels are not comparable across panels, shapes are.
  The axis is clipped below zero, which is where persistence on the clearness
  index lies for irradiance at every gap length. The rightmost point is the
  fully masked window.}\label{f1}
\end{figure*}

\subsection{Where the state of practice stops working}
\label{subsec:res_gaplength}

Fig.~\ref{f1} gives the skill against gap length. Interpolation is competitive
at one hour and only where the source is weak, and it collapses between
three and twelve hours, ending below the uncorrected source in all three
cases, where the measured context is worse than no context at all.
What the TFT loses toward the fully masked window is context, and what remains there is what the
covariates alone can do.

That remainder is the answer to the question the per-station regressions
raise, whether a mapping from the gap-free source to the measurement is
already enough. It is not, for either resource. In the
fully masked window the TFT beats gradient boosting, the strongest pointwise
competitor, which sees the same inputs at that step, by 0.11 for wind speed
and 0.04 for both irradiance channels. The margin is positive at every one of
the 204 wind and 94 irradiance stations for gaps up to twelve hours, and five
stations fall the other way in the fully masked window. The regression
fitted per station is weaker still. The Bi-GRU reaches 0.59 in a one-hour gap and 0.43 fully masked
for wind, and the TFT adds 0.014 to 0.020 on top, and 0.010 to 0.027 for
irradiance. It leads in every cross-validation fold and gap length, and on the test
cells at 197 to 204 of the 204 wind and 76 to 93 of the 94 irradiance
stations. A block bootstrap over station clusters and weeks
\cite{kuensch1989bootstrap} keeps the 95\,\% interval of the median lead over the Bi-GRU
above 0.012 for wind and 0.005 for irradiance at every gap length. In physical
units this lead is small, 0.02 to 0.03\,m/s and 0.7 to 1.2\,W/m$^2$.

The margin over boosting is the temporal structure of the gap-free source and of the
neighboring stations, which a pointwise method cannot use. If the
neighbors fail with the station, the fully masked skill falls from 0.46 to 0.21 for wind and from 0.24 to 0.21 and 0.36
to 0.31 for GHI and DHI, and stays positive.

At a six-hour gap the skill is higher on the 22 summit stations than in the
lowland, 0.67 against 0.50, because ERA5 errs far more there. The TFT's own
RMSE is larger on summits, 0.74 against 0.57\,m/s. Wind direction, a
second target of the same network, has its circular RMSE against the
reanalysis cut by 43\,\% in a one-hour gap and 25\,\% in the fully masked
window (Table~\ref{tab:split}).

\subsection{The distribution, not only the mean error}
\label{subsec:res_distribution}

At a six-hour gap the TFT leads every other method for wind speed in every
one of the ten combinations of wind class and elevation band that the
reanalysis populates, except the Bi-GRU in one of them, a summit combination
with only six evaluated hours, where it trails by 0.001. The lead over
boosting is largest above 15\,m/s of reanalysis wind, 0.60 against 0.21 in
the lowland, a class the reanalysis almost never reaches on summits. The Perkins skill score says the same, 0.94 to 0.96 for the TFT
at every gap length against 0.93 to 0.96 for the Bi-GRU and 0.90 for
boosting. Quantile mapping scores higher on that
metric from 24 hours on, and persistence up to three hours, since they preserve a
histogram and copy measured values, but both are far weaker in RMSE.

The TFT reproduces 0.95 of the measured standard deviation in the fully masked
window, against 0.94 for the Bi-GRU, 0.89 for gradient boosting and
0.87 for the per-station regression. At the 99.9th percentile
of a station the TFT is 2.7\,\% below the observed value, the Bi-GRU 3.4\,\%, gradient boosting 8.8\,\% and uncorrected ERA5
13.0\,\%.

For irradiance the distribution matters less, since the per-station
regression already reproduces 0.97 of the measured standard deviation for GHI
and 0.91 for DHI, against 0.87 for wind. Cut by the satellite's clear-sky
index at the same gap length, the TFT leads the pointwise competitors and the
Bi-GRU in all six combinations of sky class and channel, the Bi-GRU by 0.002
or more.

\begin{table}[t]
\caption{Leave-stations-out, pooled over three runs per resource. Median over
stations, same positions in both rows.}
\label{tab:lso}
\begin{center}
\footnotesize
\setlength{\tabcolsep}{3.5pt}
\begin{tabular}{@{}llrrrrrr@{}}
\toprule
& & \multicolumn{6}{c}{gap length $L$ (h)} \\
\cmidrule(l){3-8}
Target & Station & 1 & 3 & 6 & 12 & 24 & full \\
\midrule
Wind speed & in training & 0.612 & 0.544 & 0.514 & 0.489 & 0.482 & 0.468 \\
& unseen & 0.579 & 0.421 & 0.307 & 0.205 & 0.139 & 0.058 \\
\addlinespace
Wind dir. & in training & 0.428 & 0.345 & 0.300 & 0.275 & 0.261 & 0.251 \\
& unseen & 0.396 & 0.270 & 0.175 & 0.121 & 0.101 & 0.038 \\
\addlinespace
GHI & in training & 0.275 & 0.252 & 0.241 & 0.239 & --- & 0.231 \\
& unseen & 0.242 & 0.211 & 0.195 & 0.192 & --- & 0.178 \\
\addlinespace
DHI & in training & 0.438 & 0.390 & 0.370 & 0.368 & --- & 0.350 \\
& unseen & 0.423 & 0.365 & 0.332 & 0.327 & --- & 0.291 \\
\bottomrule
\end{tabular}
\end{center}
\end{table}

\subsection{Stations the model has never seen}
\label{subsec:res_lso}

What an unseen station is worth is measured in a separate experiment, three
runs per resource. Each run holds out a group of 20 of the 204 wind or 15 of
the 94 irradiance stations with a similar mix of lowland, hill and summit
sites, trains a fresh model on the rest and scores it on the held-out
stations' own test cells. The groups are disjoint, so 60 wind and 45
irradiance stations are each scored once as unseen, and
Table~\ref{tab:lso} pools them. Small groups keep training-set size from
being confounded with station novelty: the objective of the three irradiance
models is 0.334 to 0.336 against 0.338 for the model trained on all stations.
A held-out station still serves as a neighbor for the others, although its own
hours are never trained on, and the standardization and terrain statistics come
from the training set alone. Only the embedding row is missing, and we fill it
with the column mean over the learned rows, an empirical choice rather than a
principled one.

Table~\ref{tab:lso} gives the sharpest contrast in this paper. At a one-hour gap every target survives the loss of its station,
since the TFT keeps 88 to 97\,\% of the skill it has at a station it knows.
In the fully masked window the two resources part. Irradiance keeps 77\,\% for
GHI and 83\,\% for DHI. Wind keeps 12\,\% for the speed and
15\,\% for the direction. The terrain descriptors are available at an unseen
station and are used there, so the identity alone is missing and the terrain
does not stand in for it.

\section{Conclusion}
\label{sec:conclusion}

One global model per resource, a TFT turned into a masked imputer with a
gap-free meteorological source as covariate, fills the gaps of two resources
whose reference errors differ in kind, a fixed property of the site for wind
and a changing cloud field for irradiance, and what it recovers is set by the source it
is given. For wind speed, whose only source is a reanalysis with a
station-fixed terrain error, the model reaches a skill of 0.60 in a one-hour
gap and 0.46 in a fully masked window. It leads every
pointwise method in every wind class, including the strong-wind tail they
deflate. For irradiance, where a satellite retrieval already resolves the
sky, the skill is 0.29 and 0.24 for GHI and 0.45 and 0.36 for DHI.

Interpolation is worse than no context beyond a few hours, while the TFT in a fully masked window still
leads the best pointwise method by 0.04 to 0.11, a margin that comes from the
temporal structure of the source and of the neighboring stations. A
bidirectional recurrent network in the same setting recovers most of that
margin, and the TFT, ahead of it in every fold and gap length, is the most
accurate for all three targets.

What transfers to a new site depends on the resource. At a station the model
never saw, the irradiance model keeps a skill of 0.18 in the fully masked window where it has
0.23 at a known station, while the wind model falls from 0.47 to 0.06. For
wind the skill in the fully masked window is the station, so the model transfers to a new site
only for short gaps. For irradiance the satellite carries the signal and the
model transfers. The gap-free series of both
resources, with a provenance flag on every value, are archived under CC BY
4.0 \cite{walter2026dataset}, and the code is public \cite{walter2026code}.

\def\IEEEbibitemsep{0pt plus 0pt}
\bibliographystyle{IEEEtran}
\bibliography{bibliography_revision}

@article{hersbach2020era5,
  title   = {The {ERA5} global reanalysis},
  author  = {Hersbach, Hans and others},
  journal = {Q. J. R. Meteorol. Soc.},
  volume  = {146},
  number  = {730},
  pages   = {1999--2049},
  year    = {2020},
  doi     = {10.1002/qj.3803}
}

@article{houndekindo2025era5bc,
  title   = {{LSTM} and Transformer-based framework for bias correction of {ERA5} hourly wind speeds},
  author  = {Houndekindo, Freddy and Ouarda, Taha B. M. J.},
  journal = {Energy},
  volume  = {328},
  pages   = {136498},
  year    = {2025},
  doi     = {10.1016/j.energy.2025.136498}
}

@article{longshi2008qc,
  title   = {An automated quality assessment and control algorithm for surface radiation measurements},
  author  = {Long, Charles N. and Shi, Yan},
  journal = {Open Atmos. Sci. J.},
  volume  = {2},
  number  = {1},
  pages   = {23--37},
  year    = {2008},
  doi     = {10.2174/1874282300802010023}
}

@inproceedings{denhard2022gapfill,
  title     = {A comparison of time-series gap-filling methods to impute solar radiation data},
  author    = {Denhard, Aidan and Bandyopadhyay, Soutir and Habte, Aron and Sengupta, Manajit},
  booktitle = {Proc. ISES Solar World Congr. 2021},
  address   = {Virtual},
  pages     = {1--12},
  year      = {2021},
  note      = {doi: 10.18086/swc.2021.38.03}
}

@inproceedings{cao2018brits,
  title     = {{BRITS}: bidirectional recurrent imputation for time series},
  author    = {Cao, Wei and Wang, Dong and Li, Jian and Zhou, Hao and Li, Lei and Li, Yitan},
  booktitle = {Adv. Neural Inf. Process. Syst. (NeurIPS)},
  address   = {Montr{\'e}al, Canada},
  volume    = {31},
  pages     = {6775--6785},
  year      = {2018}
}

@inproceedings{cini2022grin,
  title     = {Filling the gaps: multivariate time series imputation by graph neural networks},
  author    = {Cini, Andrea and Marisca, Ivan and Alippi, Cesare},
  booktitle = {Proc. Int. Conf. Learn. Represent. (ICLR)},
  address   = {Virtual},
  year      = {2022}
}

@article{du2023saits,
  title   = {{SAITS}: self-attention-based imputation for time series},
  author  = {Du, Wenjie and C{\^o}t{\'e}, David and Liu, Yan},
  journal = {Expert Syst. Appl.},
  volume  = {219},
  pages   = {119619},
  year    = {2023},
  doi     = {10.1016/j.eswa.2023.119619}
}

@article{lim2021tft,
  title   = {Temporal fusion transformers for interpretable multi-horizon time series forecasting},
  author  = {Lim, Bryan and Ar{\i}k, Sercan {\"O}. and Loeff, Nicolas and Pfister, Tomas},
  journal = {Int. J. Forecast.},
  volume  = {37},
  number  = {4},
  pages   = {1748--1764},
  year    = {2021},
  doi     = {10.1016/j.ijforecast.2021.03.012}
}

@article{roberts2017cv,
  title   = {Cross-validation strategies for data with temporal, spatial, hierarchical, or phylogenetic structure},
  author  = {Roberts, David R. and others},
  journal = {Ecography},
  volume  = {40},
  number  = {8},
  pages   = {913--929},
  year    = {2017},
  doi     = {10.1111/ecog.02881}
}

@misc{walter2026dataset,
  title  = {Gap-filled wind and irradiance records for {German} weather stations, 2023--2026},
  author = {Walter, Viktor},
  year   = {2026},
  howpublished = {Zenodo. [Dataset]},
  note   = {doi: 10.5281/zenodo.22831189}
}

@article{dong2026residual,
  title   = {A residual learning framework for {ERA5} offshore wind speed bias correction and gap reconstruction toward offshore wind energy applications},
  author  = {Dong, Dibo and others},
  journal = {Energies},
  volume  = {19},
  number  = {15},
  pages   = {3617},
  year    = {2026},
  doi     = {10.3390/en19153617}
}

@article{carta2013mcp,
  title   = {A review of measure-correlate-predict {(MCP)} methods used to estimate long-term wind characteristics at a target site},
  author  = {Carta, Jos{\'e} A. and Vel{\'a}zquez, Sergio and Cabrera, Pedro},
  journal = {Renew. Sustain. Energy Rev.},
  volume  = {27},
  pages   = {362--400},
  year    = {2013},
  doi     = {10.1016/j.rser.2013.07.004}
}

@article{vonstorch1999inflation,
  title   = {On the use of ``inflation'' in statistical downscaling},
  author  = {von Storch, Hans},
  journal = {J. Clim.},
  volume  = {12},
  number  = {12},
  pages   = {3505--3506},
  year    = {1999},
  doi     = {10.1175/1520-0442(1999)012<3505:OTUOII>2.0.CO;2}
}

@article{perkins2007pss,
  title   = {Evaluation of the {AR4} climate models' simulated daily maximum temperature, minimum temperature, and precipitation over {Australia} using probability density functions},
  author  = {Perkins, Sarah E. and Pitman, Andrew J. and Holbrook, Neil J. and McAneney, John},
  journal = {J. Clim.},
  volume  = {20},
  number  = {17},
  pages   = {4356--4376},
  year    = {2007},
  doi     = {10.1175/JCLI4253.1}
}

@article{medina2025tftimputation,
  title   = {Improving prediction region accuracy in marine animal movement with temporal fusion transformer},
  author  = {Medina Hern{\'a}ndez, Jorge and Rodr{\'i}guez, Jorge P. and McMahon, Clive R. and Sequeira, Ana M. M. and Egu{\'i}luz, V{\'i}ctor M.},
  journal = {Sci. Rep.},
  volume  = {16},
  pages   = {297},
  year    = {2025},
  doi     = {10.1038/s41598-025-29520-2}
}

@electronic{dwd2026cdc,
  title   = {Ten-minute station observations of wind and solar radiation, {Germany}},
  author  = {{Deutscher Wetterdienst}},
  year    = {2026},
  url     = {https://opendata.dwd.de/climate_environment/CDC/observations_germany/climate/10_minutes/},
  note    = {Accessed: Aug. 31, 2026}
}

@article{schroedter2017cams,
  title   = {Fast radiative transfer parameterisation for assessing the surface solar irradiance: {The} {Heliosat-4} method},
  author  = {Qu, Zhipeng and others},
  journal = {Meteorol. Z.},
  volume  = {26},
  number  = {1},
  pages   = {33--57},
  year    = {2017},
  doi     = {10.1127/metz/2016/0781}
}

@article{polo2016siteadaptation,
  title   = {Preliminary survey on site-adaptation techniques for satellite-derived and reanalysis solar radiation datasets},
  author  = {Polo, Jes{\'u}s and others},
  journal = {Sol. Energy},
  volume  = {132},
  pages   = {25--37},
  year    = {2016},
  doi     = {10.1016/j.solener.2016.03.001}
}

@article{rad2026era5recon,
  title   = {Machine learning for reconstructing meteorological data using {ERA5}},
  author  = {Rad, Abdullah Kaviani and Nematollahi, Mohammad Javad and Abedini, Yousefali},
  journal = {Results Eng.},
  volume  = {31},
  pages   = {111512},
  year    = {2026},
  doi     = {10.1016/j.rineng.2026.111512}
}

@article{kuensch1989bootstrap,
  title   = {The jackknife and the bootstrap for general stationary observations},
  author  = {K{\"u}nsch, Hans R.},
  journal = {Ann. Statist.},
  volume  = {17},
  number  = {3},
  pages   = {1217--1241},
  year    = {1989},
  doi     = {10.1214/aos/1176347265}
}

@electronic{walter2026code,
  title   = {Code for gap filling of wind and irradiance records with a global {TFT}},
  author  = {V. Walter},
  year    = {2026},
  howpublished = {GitHub},
  url     = {https://github.com/vikwal/wind-irradiance-gap-filling-tft}
}

\end{document}